\documentclass[letterpaper,journal]{IEEEtran}
\usepackage{amsmath,amsfonts,amssymb}
\usepackage{algorithmic}
\usepackage{algorithm}
\usepackage{array}
\usepackage[caption=false,font=normalsize,labelfont=sf,textfont=sf]{subfig}
\usepackage{textcomp}
\usepackage{stfloats}
\usepackage{url}
\usepackage{verbatim}
\usepackage{graphicx}
\usepackage{cite}
\usepackage[table]{xcolor}
\usepackage{booktabs}
\usepackage{capt-of}
\usepackage{multirow}
\definecolor{firstgreen}{RGB}{128,204,40}
\definecolor{secondgreen}{RGB}{191,229,136}
\newcommand{\fst}[1]{\cellcolor{firstgreen}\textbf{#1}}
\newcommand{\snd}[1]{\cellcolor{secondgreen}#1}
\newcommand{\fstR}[1]{\multicolumn{1}{>{\columncolor{firstgreen}[\dimexpr\tabcolsep-0.6pt\relax][\tabcolsep]}c}{\textbf{#1}}}
\newcommand{\sndR}[1]{\multicolumn{1}{>{\columncolor{secondgreen}[\dimexpr\tabcolsep-0.6pt\relax][\tabcolsep]}c}{#1}}
\renewcommand{\IEEEtitletopspaceextra}{0.18in}
\usepackage[protrusion=false,expansion=true]{microtype}
\makeatletter
\def\section{\@startsection{section}{1}{\z@}{1.5ex plus 1.5ex minus 0.5ex}{0.7ex plus 1ex minus 0ex}{\normalfont\normalsize\centering\scshape}}
\def\subsection{\@startsection{subsection}{2}{\z@}{1.5ex plus 1.5ex minus 0.5ex}{0.7ex plus .5ex minus 0ex}{\normalfont\normalsize\itshape}}
\makeatother
\AtBeginDocument{%
\setlength{\abovedisplayskip}{4pt plus 2pt minus 2pt}%
\setlength{\belowdisplayskip}{4pt plus 2pt minus 2pt}%
\setlength{\abovedisplayshortskip}{2pt plus 2pt}%
\setlength{\belowdisplayshortskip}{3pt plus 2pt minus 1pt}}

\begin{document}
\bstctlcite{IEEEexample:BSTcontrol}

\title{\fontsize{18}{20}\selectfont CrossFunGrasp: Cross-Embodiment Functional Grasp Synthesis via Coordinated Optimization of Functional Contacts and Grasp Stability}

\author{
Xiangyu Zhang$^{1}$, Aiguo Song$^{1,*}$, Linhu Wei$^{1}$, Xinyi Li$^{1}$, Xianyi Zhu$^{1}$, Zhiyuan Wu$^{2}$
\thanks{$^1$Xiangyu Zhang, Aiguo Song, Linhu Wei, Xinyi Li, Xianyi Zhu are with the School of Instrument Science and Engineering, Southeast University, Nanjing 210096, China}
\thanks{$^2$Zhiyuan Wu is with the Department of Engineering, King's College London, Strand, London, WC2R 2LS, United Kingdom.}
\thanks{$^{*}$Correspondence to: Aiguo song$<$a.g.song@seu.edu.cn$>$}
}


\maketitle
\thispagestyle{empty}

\begin{abstract}
Using an object requires a functional grasp, in which a functional finger operates the functional part, such as the trigger of a drill, while the supporting fingers hold the object.
Cross-embodiment grasp synthesis generates stable grasps for different dexterous hands but does not consider how the object is used, whereas functional grasping methods rely on hand-specific training or retargeting, limiting their adaptation to other hands.
Moreover, placing the functional finger restricts the wrist pose and the supporting fingers, and existing methods do not coordinate this constraint with grasp stability.
We propose CrossFunGrasp, a cross-embodiment functional grasp synthesis framework that separates the operating contacts of a human grasp from its holding contacts.
It aligns the functional finger with the functional part and uses the holding contacts as a prior for the supporting fingers.
Grasp stability is then optimized while the functional finger alignment is preserved.
Without training on any robot hand, CrossFunGrasp reaches an average functional success rate of 80.0\% and a grasp success rate of 85.5\% on nine objects and three hands, against at most 29.6\% and 78.5\% for five state-of-the-art methods.
On a real X-Hand, its functional success rate is 78.0\%.
\textit{Project page:} \url{https://shanexyzhang.github.io/Crossfungrasp/}
\end{abstract}


\section{Introduction}

\begin{figure}[!t]
\centering
\includegraphics[trim=0 3.5bp 0 4bp, clip, width=0.9\columnwidth]{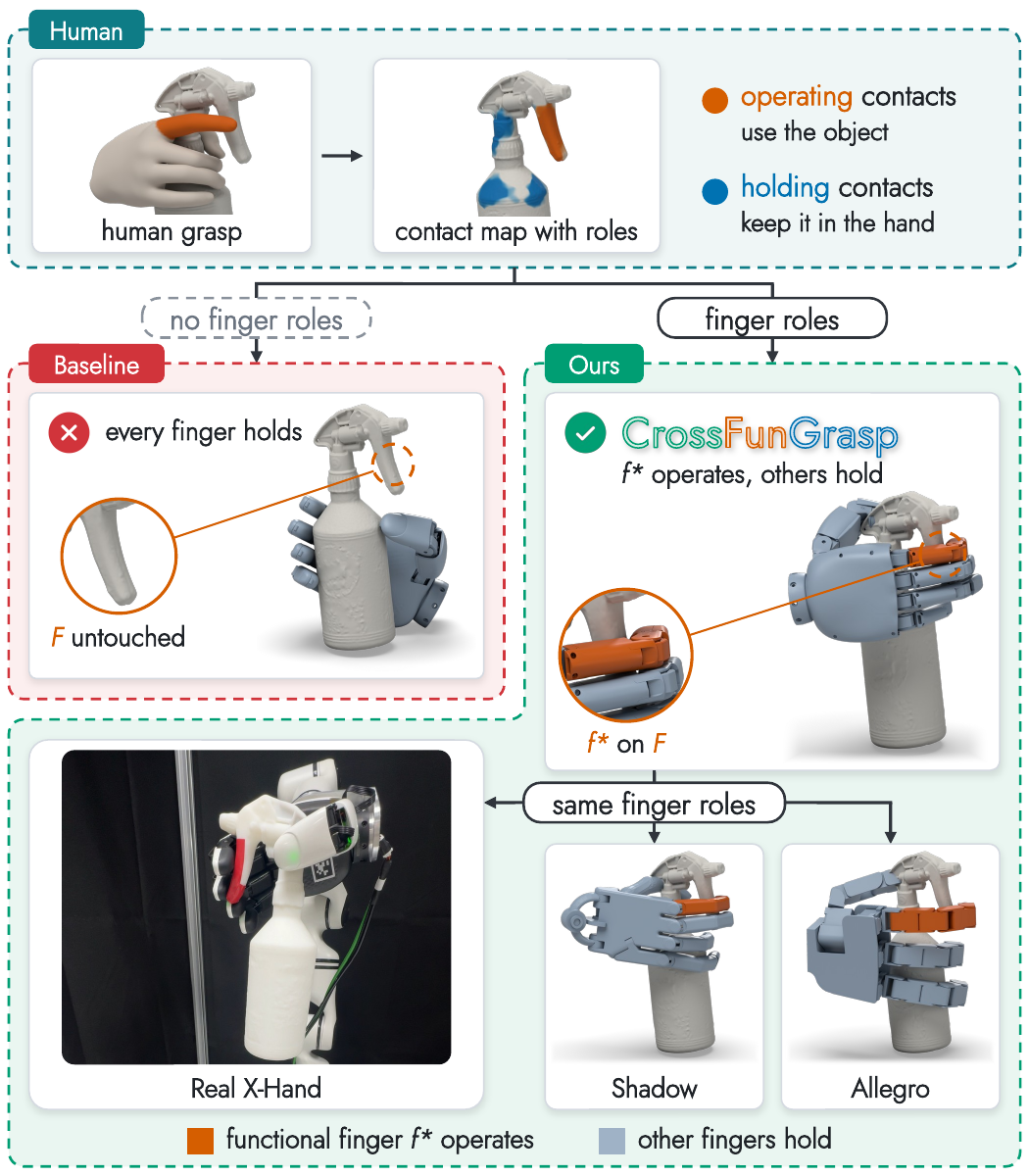}
\caption{
A grasp of a trigger sprayer from OakInk~\cite{yang2022oakink} by CrossFunGrasp.
Top: the human index finger operates the trigger while the other fingers hold the neck, and the predicted functional human contact map separates operating from holding contacts.
Middle: without finger roles, every finger of CEDex~\cite{wu2025cedex} holds the sprayer and the functional part $F$ remains untouched, whereas the functional finger $f^*$ of CrossFunGrasp operates $F$.
Bottom: the same finger roles are preserved on the real X-Hand and on the Shadow and Allegro hands.}
\label{fig:teaser}
\end{figure}

\IEEEPARstart{H}{umans} grasp tools in order to use them, e.g., a spray bottle to pull its trigger or a camera to press its shutter.
Such use requires a functional grasp~\cite{agarwal2023dexfunctional, hang2024dexfuncgrasp}, in which a functional finger operates the functional part of the object while the supporting fingers hold the object.
For robots, such grasps have to be synthesized for dexterous hands that differ in finger number, link length and joint configuration.
Cross-embodiment grasp synthesis handles these differences with object-centric representations~\cite{li2023gendexgrasp, wu2025cedex}, interaction-centric representations~\cite{wei2025dro} or generative models conditioned on the hand morphology~\cite{wu2026diffmorphgrasp}.
However, these methods aim at stable grasps, and a stable grasp does not guarantee that the object can be used, as illustrated in Fig.~\ref{fig:teaser}.

Cross-embodiment functional grasping, in which a grasp has to be both functional and stable on hands with different kinematic structures, poses two challenges.
First, the function has to be transferred across hands with different kinematics, while the functional part is often as small as a trigger or a button and leaves little tolerance for the functional finger.
Learning-based methods~\cite{hang2024dexfuncgrasp, wei2024dexgys, zhang2025dextog} are mostly developed for a specific hand, and those for several hands are restricted to the hands within their training distribution~\cite{lin2025unifucgrasp, zhang2024dexgraspdiffusion}.
Retargeting methods~\cite{qin2023anyteleop, huang2025fungrasp} let the target hand follow the pose of a source hand, and the kinematic differences between the two hands may leave the retargeted functional finger off the functional part.
Second, function and stability are coupled within one hand.
Placing the functional finger on the functional part restricts the wrist pose and the supporting fingers, whereas optimizing stability over the entire hand may move the functional finger away from this part.
Existing methods generate or retarget the hand pose as a whole and do not coordinate the two finger roles with grasp stability, which calls for optimizing stability with the function kept as a constraint.

Recent cross-embodiment methods use the contact map as a hand-agnostic intermediate representation~\cite{li2023gendexgrasp, wu2025cedex}, which allows each hand to reach the contacts with its own kinematics.
However, a contact map treats all contacts alike and does not distinguish the few contacts that operate the object from those that hold it.
To address the above challenges, we propose \textbf{CrossFunGrasp}, a \textbf{\underline{Cross}}-embodiment \textbf{\underline{Fun}}ctional \textbf{\underline{Grasp}} synthesis framework that aligns human contacts with diverse hand kinematics according to finger roles while optimizing grasp stability under functional constraints.
As illustrated in Fig.~\ref{fig:teaser}, CrossFunGrasp incorporates finger roles into human contact representations to distinguish operating contacts from holding contacts, with these roles specified by the task or inferred from human grasps~\cite{yang2022oakink, jian2023affordpose}.
For the first challenge, the functional finger is aligned with the functional part rather than with the exact human contacts, so that it operates the object within the reach of each hand.
The holding contacts are adapted to the links of each hand as a prior for the supporting fingers, without human hand pose retargeting.
For the second challenge, grasp stability is optimized over the wrist pose and the supporting fingers to resist external forces while the functional finger alignment is preserved.

Our contributions can be summarized as follows:
\begin{itemize}
\item We propose CrossFunGrasp, a cross-embodiment functional grasp synthesis framework that incorporates finger roles into human contacts and aligns the operating and holding contacts with diverse hand kinematics according to these roles.
\item We formulate functional grasp synthesis as stability optimization under functional constraints, and develop a refinement that adjusts the wrist pose and the supporting fingers while preserving the functional finger alignment.
\item Experiments on three dexterous hands show that CrossFunGrasp reaches an average functional success rate of 80.0\% and a grasp success rate of 85.5\%, against at most 29.6\% and 78.5\% for five state-of-the-art methods. On a real X-Hand, its functional success rate is 78.0\%.
\end{itemize}

\section{Related Work}

\subsection{Cross-Embodiment Dexterous Grasp Synthesis}

Dexterous grasps are synthesized with differentiable force closure~\cite{liu2021dfc} or bilevel optimization~\cite{chen2025bodex}, and most models learned from the resulting datasets~\cite{wang2023dexgraspnet} adopt robot-centric representations~\cite{xu2023unidexgrasp} that are specific to one hand.
Object-centric representations remove this dependence by predicting contact maps~\cite{li2023gendexgrasp, wu2025cedex} on the object.
More recent methods model the hand-object relation with interaction-centric representations~\cite{wei2025dro}, condition the generation on the hand morphology~\cite{wu2026diffmorphgrasp} or establish a functional correspondence between the links of different hands~\cite{zou2026funcograsp}.
However, these methods aim at stable grasps and do not specify which finger operates the functional part of the object.

\begin{figure}[!t]
\centering
\includegraphics[trim=0 3.5bp 0 3.5bp, clip, width=0.9\columnwidth]{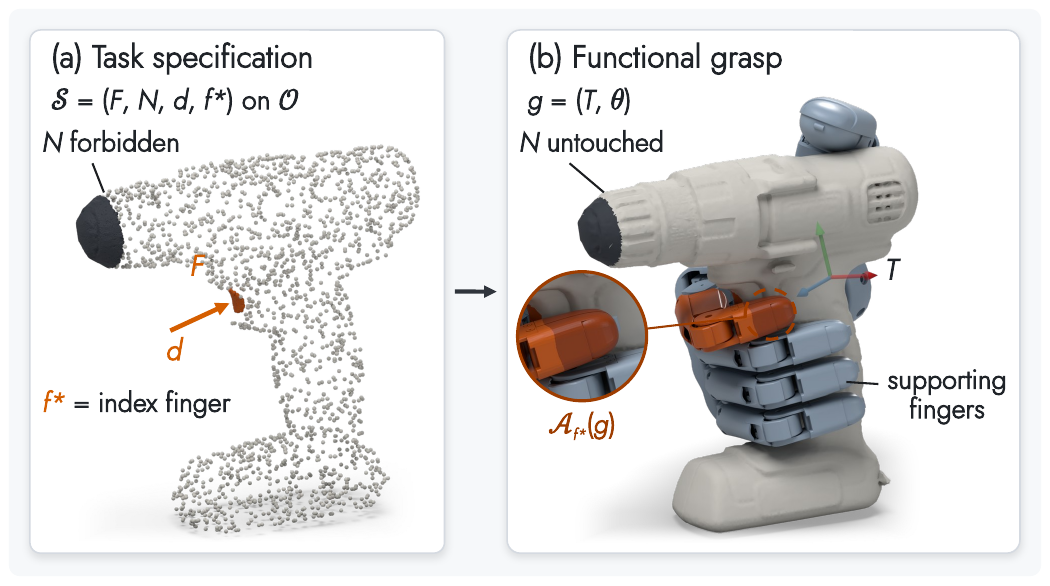}
\caption{Problem formulation on a power drill.
(a) Task specification $\mathcal{S}=(F,N,\boldsymbol{d},f^*)$ on the point cloud $\mathcal{O}$, in which the functional part $F$ (orange) is the trigger, the pressing direction $\boldsymbol{d}$ points into it, the forbidden region $N$ (dark gray) is the chuck, and the functional finger $f^*$ is the index finger.
(b) Functional grasp $\boldsymbol{g}=(\boldsymbol{T},\boldsymbol{\theta})$ of the X-Hand with the wrist pose $\boldsymbol{T}$ (axes), in which $f^*$ (orange) operates $F$ through its fingertip region $\mathcal{A}_{f^*}(\boldsymbol{g})$ (enlarged), the supporting fingers hold the drill and the hand does not touch $N$.}
\label{fig:problem}
\end{figure}

\begin{figure*}[!t]
\centering
\includegraphics[trim=13bp 12bp 14.5bp 3bp, clip, width=0.97\textwidth]{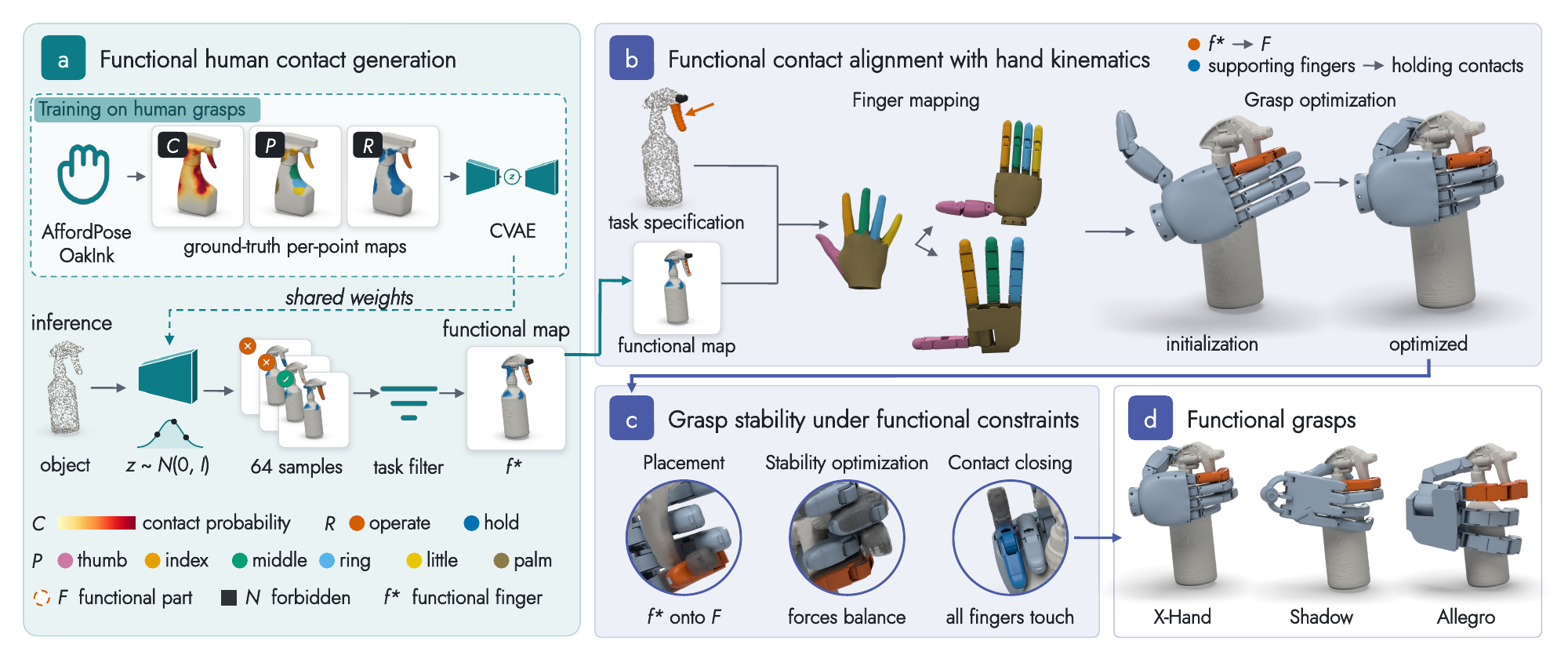}
\caption{Overview of CrossFunGrasp.
\textbf{(a) Functional human contact generation.} A CVAE predicts the contact probability $C$, the hand part $P$ and the role $R$ at every object point, and a task filter keeps the samples that operate the functional part, which give the functional finger $f^*$.
\textbf{(b) Functional contact alignment with hand kinematics.} The functional finger is aligned with the functional part $F$ and the supporting fingers with the human holding contacts under a shared wrist pose.
\textbf{(c) Grasp stability under functional constraints.} The wrist pose and the supporting fingers are adjusted to resist external forces while the functional finger stays on $F$.
\textbf{(d) Functional grasps.} The functional finger operates the trigger on all three hands.}
\label{fig:pipeline}
\end{figure*}

\subsection{Functional Dexterous Grasping}

DexFuncGrasp~\cite{hang2024dexfuncgrasp} learns category-level functional grasps for the Shadow Hand from human demonstrations, and later methods condition grasp generation on affordances, tasks or language instructions~\cite{wei2024dexgys, zhang2025dextog, opendexgrasp2026}.
Most of these methods are developed for a single hand, and those for several hands rely on functional grasp datasets annotated for each hand~\cite{lin2025unifucgrasp} or on hand class embeddings~\cite{zhang2024dexgraspdiffusion}, which restricts them to the hands in their training data.
FunGrasp~\cite{huang2025fungrasp} retargets a human grasp to several hands and trains a reinforcement learning policy for each, and FunGrasp-Zero~\cite{lin2026fungraspzero} trains one policy on several hands and transfers it to unseen hands.
Closer to our work, ContactGrasp~\cite{brahmbhatt2019contactgrasp} optimizes each hand model to match object-centric contact maps of human demonstrations, but these maps do not assign the contacts to fingers.
Recent methods optimize the fingers toward per-finger contact regions predicted from human demonstrations~\cite{han2026fsag} or inferred with multimodal large language models~\cite{jian2025zerodexgrasp}, but do not address hands with different numbers of fingers and links.
In contrast, CrossFunGrasp requires no policy training, separates operating from holding contacts, adapts both to hands of different kinematic structures and coordinates them with grasp stability.

\section{Problem Formulation}
\label{sec:problem}

We consider a dexterous hand $\mathcal{H}$ with $m$ joints that grasps an object in order to use it.
The object is given as a point cloud $\mathcal{O}=\{(\boldsymbol{p}_i,\boldsymbol{n}_i)\}_{i=1}^{M}$ of $M$ points with positions $\boldsymbol{p}_i\in\mathbb{R}^3$ and outward unit normals $\boldsymbol{n}_i\in\mathbb{R}^3$.
A grasp configuration $\boldsymbol{g}=(\boldsymbol{T},\boldsymbol{\theta})$ consists of the wrist pose $\boldsymbol{T}\in SE(3)$ and the joint angles $\boldsymbol{\theta}\in\mathbb{R}^{m}$ of $\mathcal{H}$ within their limits.

The use of the object is described by a task specification $\mathcal{S}=(F,N,\boldsymbol{d},f^*)$ (Fig.~\ref{fig:problem}).
The functional part $F$ is the region of the object to be operated, and the pressing direction $\boldsymbol{d}$ points into the object at $F$.
The forbidden region $N$ should not be touched by the hand.
The functional finger $f^*$ operates $F$ through its fingertip region $\mathcal{A}_{f^*}(\boldsymbol{g})$, which is the part of its distal link within 25~mm of the fingertip, and the other fingers are the supporting fingers, which hold the object.
For categories with part annotations, $F$, $\boldsymbol{d}$ and $N$ are derived from them, and $f^*$ can be inferred from human grasps (Sec.~\ref{sec:stage1}).
For other objects, $\mathcal{S}$ is annotated once per object.

We formulate functional grasp synthesis as the optimization of grasp stability under functional constraints,
\begin{equation}
\boldsymbol{g}^{*}=\arg\min_{\boldsymbol{g}\in\mathcal{G}}\,
\mathcal{E}_{\mathrm{wrench}}(\boldsymbol{g})
\quad\mathrm{s.t.}\quad
\delta_{\min}(\boldsymbol{g})\leq\kappa,
\label{eq:objective}
\end{equation}
where $\mathcal{E}_{\mathrm{wrench}}$ measures how far the grasp is from resisting external forces (Sec.~\ref{sec:refine}), $\delta_{\min}(\boldsymbol{g})$ is the minimum distance between $\mathcal{A}_{f^*}(\boldsymbol{g})$ and $F$, $\kappa$ is the alignment tolerance, and $\mathcal{G}$ contains the configurations in which the hand neither penetrates the object nor touches $N$.
As the functional constraint holds only in a small region of the configuration space, CrossFunGrasp first finds grasps that satisfy the constraints with the help of human contacts and then minimizes $\mathcal{E}_{\mathrm{wrench}}$ around them with the constraints preserved.

\section{Methodology}
\label{sec:method}

Fig.~\ref{fig:pipeline} shows an overview of CrossFunGrasp, which follows the finger roles from the human grasp to the robot hand.

\subsection{Functional Human Contact Generation}
\label{sec:stage1}

A contact map describes where a human hand touches an object, but not what each contact is for.
Inspired by~\cite{liu2023contactgen}, we describe a human grasp and the roles of its contacts with a contact map $\boldsymbol{C}\in[0,1]^{M}$, a part map $\boldsymbol{P}\in\{0,1\}^{M\times B}$ and a role map $\boldsymbol{R}\in\{0,1\}^{M}$.
The contact map gives the contact probability of each object point~\cite{brahmbhatt2019contactdb}, and the part map gives the one-hot label of the closest of the $B=16$ parts of the MANO hand~\cite{romero2017mano}.
The role map separates the operating contacts on the functional part, such as a trigger or a pump head ($R_i=1$), from the holding contacts ($R_i=0$).
It is labeled from the annotations of AffordPose~\cite{jian2023affordpose} and OakInk~\cite{yang2022oakink}, with $\boldsymbol{R}=\boldsymbol{0}$ for a grasp that only holds the object.

As a role is a property of a contact, it is predicted together with the hand part and conditioned on the contact map.
A CVAE models the three maps conditioned on $\mathcal{O}$ with two decoders as
\begin{equation}
\begin{aligned}
p(\boldsymbol{C},\boldsymbol{P},\boldsymbol{R}\mid\mathcal{O})&=p(\boldsymbol{P},\boldsymbol{R}\mid\boldsymbol{C},\mathcal{O})\,p(\boldsymbol{C}\mid\mathcal{O}),\\
\hat{\boldsymbol{C}}=D_c(\boldsymbol{z}_c,\boldsymbol{F}^o),&\quad
(\hat{\boldsymbol{P}},\boldsymbol{\rho})=D_p(\boldsymbol{z}_p,\boldsymbol{C},\boldsymbol{F}^o),
\end{aligned}
\label{eq:cvae}
\end{equation}
where the hat marks a prediction, $\boldsymbol{F}^o$ are the point features of $\mathcal{O}$, $\boldsymbol{z}_c$ and $\boldsymbol{z}_p$ are latent codes inferred in training by a contact encoder and a part-role encoder, and $\rho_i$ is the logit of an operating contact at point $i$.
In addition to the reconstruction losses on $\boldsymbol{C}$ and $\boldsymbol{P}$ and the KL loss on the latent codes, the CVAE is trained with a role loss.
Since the role is defined only at contacts, this loss weights the binary cross-entropy $\ell_i$ of each point by its contact probability,
\begin{equation}
\mathcal{L}_R=\frac{\sum_i C_i\,\ell_i}{\sum_i C_i},
\label{eq:role_loss}
\end{equation}
where $\ell_i=-w^+R_i\log\sigma(\rho_i)-(1-R_i)\log(1-\sigma(\rho_i))$ and the weight $w^+=10$ compensates for the few operating contacts.

At inference, the latent codes of $K$ samples are drawn from the prior for each object, the part decoder takes $\hat{\boldsymbol{C}}$ in place of $\boldsymbol{C}$, and $\hat{\boldsymbol{C}}$ and $\hat{\boldsymbol{P}}$ serve as the maps $\boldsymbol{C}$ and $\boldsymbol{P}$ of a sample, whose operating contacts are the points $\mathcal{I}_{\mathrm{op}}=\{i\mid C_i\ge0.5,\ \sigma(\rho_i)\ge0.5\}$.
Since most training grasps do not operate the object, a task filter keeps a sample only if $|\mathcal{I}_{\mathrm{op}}|\ge5$, at least 80\% of their contact probability lies on the annotated part that contains $F$, and the largest share of this probability falls on a finger, the functional finger of the sample,
\begin{equation}
f^*=\arg\max_{f}\sum_{i\in\mathcal{I}_{\mathrm{op}}}C_i\sum_{b\in f}P_{ib},
\label{eq:fstar}
\end{equation}
where $f$ runs over the five fingers and the palm, and $b$ over the hand parts of $f$.
A retained sample thus provides the functional finger and the holding contacts for the alignment in Sec.~\ref{sec:stage2}, and $f^*$ is taken from $\mathcal{S}$ for categories without human grasps that operate them.

\subsection{Functional Contact Alignment with Hand Kinematics}
\label{sec:stage2}

The two kinds of contacts are transferred to the target hand in different ways.
The task only requires the functional finger to act on $F$, whereas the exact human contact points on $F$ may not be reachable together with the holding contacts by a hand with different link lengths.
We therefore align the functional finger with $F$ as a whole and the supporting fingers and palm with the human holding contacts, which indicate where the object can be held.

The functional alignment objective is defined as
\begin{equation}
\mathcal{E}_{\mathrm{func}}(\boldsymbol{g})=\sum_j\omega_j\delta_j,
\qquad
\delta_j=\min_{\boldsymbol{a}\in\mathcal{A}_{f^*}(\boldsymbol{g})}
\lVert\boldsymbol{f}_j-\boldsymbol{a}\rVert_2,
\label{eq:role}
\end{equation}
where $\boldsymbol{f}_j$ are points sampled on $F$ and $\boldsymbol{\omega}=\mathrm{softmax}(-\boldsymbol{\delta}/\tau)$ with temperature $\tau$.
This soft minimum over $F$ draws the fingertip region toward the nearest part of $F$ instead of a fixed target point, so that the contact is established where the target hand kinematics allow.

For the supporting fingers and the palm, we first establish a correspondence between human hand parts and robot links according to the target hand kinematics.
Multiple human hand parts can be assigned to the same robot link while preserving their contact locations on the object, e.g., mapping the little finger to the ring finger on four-fingered hands and merging the middle segment into the distal link on hands with two links per finger.
The holding contact map then excludes the contacts on $F$ and $N$ and those assigned to the functional finger,
\begin{equation}
C_i^{\mathrm{h}}=C_i\,\mathbf{1}[\boldsymbol{p}_i\notin F\cup N]\,\mathbf{1}[\pi(i)\notin\Pi_{f^*}],
\label{eq:holding}
\end{equation}
where $\pi(i)$ denotes the robot link assigned to point $i$ and $\Pi_{f^*}$ the set of links of the functional finger.
Following the SDF-based contact optimization of~\cite{liu2023contactgen,wu2025cedex}, the holding alignment objective is given by
\begin{equation}
\mathcal{E}_{\mathrm{hold}}(\boldsymbol{g})
=\sum_i C_i^{\mathrm{h}}
\left|\mathrm{SDF}_{\pi(i)}(\boldsymbol{p}_i)\right|,
\label{eq:hold}
\end{equation}
where $\mathrm{SDF}_{\pi(i)}(\boldsymbol{p}_i)$ is the signed distance from robot link $\pi(i)$ to object point $\boldsymbol{p}_i$.

Both objectives are minimized over one grasp configuration $\boldsymbol{g}=(\boldsymbol{T},\boldsymbol{\theta}_{\mathrm{f}},\boldsymbol{\theta}_{\mathrm{s}})$, where $\boldsymbol{\theta}_{\mathrm{f}}$ and $\boldsymbol{\theta}_{\mathrm{s}}$ denote the joint angles of the functional and supporting fingers, together with three feasibility terms as
\begin{equation}
\begin{aligned}
\mathcal{E}(\boldsymbol{g})={}&\lambda_{\mathrm{func}}\mathcal{E}_{\mathrm{func}}(\boldsymbol{g})
+\mathcal{E}_{\mathrm{hold}}(\boldsymbol{g})
+\lambda_{\mathrm{phys}}\mathcal{E}_{\mathrm{phys}}(\boldsymbol{g})\\
&+\lambda_N\mathcal{E}_N(\boldsymbol{g})
+\lambda_{\mathrm{pen}}\mathcal{E}_{\mathrm{pen}}(\boldsymbol{g}).
\end{aligned}
\label{eq:energy}
\end{equation}
Since the first two terms share the wrist pose $\boldsymbol{T}$, the holding contacts favor, among the wrist poses that bring the functional finger to $F$, those from which the supporting fingers can hold the object.
Following~\cite{zhong2025dexgraspanything}, $\mathcal{E}_{\mathrm{phys}}$ incorporates surface pulling~\cite{xu2023unidexgrasp}, external penetration repulsion~\cite{li2023gendexgrasp} and self-penetration repulsion~\cite{xu2023unidexgrasp}.
The forbidden region term $\mathcal{E}_N$ discourages contacts with regions that interfere with object use, and the penetration term $\mathcal{E}_{\mathrm{pen}}$ penalizes collisions across the entire hand, including the wrist and forearm,
\begin{equation}
\begin{aligned}
\mathcal{E}_N(\boldsymbol{g})&=\sum_{\boldsymbol{x}}
\max\bigl(0,\eta-d_N(\boldsymbol{x})\bigr)^2,\\
\mathcal{E}_{\mathrm{pen}}(\boldsymbol{g})&=\sum_{\boldsymbol{x}}
\max\bigl(0,-\phi(\boldsymbol{x})\bigr)^2,
\end{aligned}
\label{eq:dense}
\end{equation}
where $\boldsymbol{x}$ represents densely sampled hand surface points, $d_N(\boldsymbol{x})$ is the distance to $N$, $\eta$ is a distance margin, and $\phi$ is the signed distance field of the object.

\subsection{Grasp Stability under Functional Constraints}
\label{sec:refine}

The alignment places the contacts but does not optimize stability, which is the objective of Problem~\eqref{eq:objective}.
Since the placement of the functional finger constrains the wrist pose and the supporting contacts, improving stability by freely optimizing the entire hand may compromise the function.
Inspired by~\cite{chen2025bodex}, we refine the grasp by optimizing its stability under functional constraints, retaining the joint configuration of the functional finger and adjusting the wrist pose and the supporting fingers.

For the few grasps whose fingertip region remains farther than $\kappa=5$~mm from $F$ after the alignment, a placement step first restores the functional constraint by searching over the joint angles of the functional finger alone.
Given the resulting grasp $\boldsymbol{g}^{0}=(\boldsymbol{T}^{0},\boldsymbol{\theta}_{\mathrm{f}}^{0},\boldsymbol{\theta}_{\mathrm{s}}^{0})$, we minimize a stability objective $\mathcal{E}_{\mathrm{stab}}(\boldsymbol{g})$ over $\boldsymbol{T}$ and $\boldsymbol{\theta}_{\mathrm{s}}$ with $\boldsymbol{g}=(\boldsymbol{T},\boldsymbol{\theta}_{\mathrm{f}}^{0},\boldsymbol{\theta}_{\mathrm{s}})$.
To evaluate the ability of a grasp to resist an external wrench $\boldsymbol{w}$, we employ the wrench residual~\cite{chen2025bodex}
\begin{equation}
r(\boldsymbol{w};\boldsymbol{g})=
\min_{\boldsymbol{\alpha}\geq\boldsymbol{0}}
\lVert\boldsymbol{G}(\boldsymbol{g})\boldsymbol{\alpha}-\boldsymbol{w}\rVert_2^2
+\gamma\lVert\boldsymbol{\alpha}\rVert_2^2,
\label{eq:residual}
\end{equation}
where $\boldsymbol{G}(\boldsymbol{g})$ consists of primitive wrenches from linearized friction cones at the hand surface points closest to the object, weighted by a sigmoid function of their distances to the object, $\boldsymbol{\alpha}$ denotes the wrench coefficients, and $\gamma$ is a regularization weight.
As the functional finger keeps its configuration at execution and only the supporting fingers close, the grasp has to resist external forces and to balance the net wrench of the closing fingers, which is expressed as
\begin{equation}
\mathcal{E}_{\mathrm{wrench}}(\boldsymbol{g})=
\sum_{k=1}^{6}r\bigl([-\boldsymbol{e}_k;\boldsymbol{0}];\boldsymbol{g}\bigr)
+\lambda_{\mathrm{c}}r(-\boldsymbol{w}_{\mathrm{c}};\boldsymbol{g}),
\label{eq:wrench}
\end{equation}
where $\boldsymbol{e}_k$ represents the six unit force directions along $\pm x$, $\pm y$ and $\pm z$, and $\boldsymbol{w}_{\mathrm{c}}$ is the estimated net wrench of the closing supporting fingers, obtained by summing their unit contact normal wrenches weighted by contact weights capped at 1.

Since changes in the wrist pose also move the functional finger, the constraint of Problem~\eqref{eq:objective} is kept as the penalty
\begin{equation}
\mathcal{E}_{\mathrm{pres}}(\boldsymbol{g})=
\max\bigl(0,\delta_{\min}(\boldsymbol{g})-\max(\kappa,\delta_0)\bigr)^2,
\label{eq:preserve}
\end{equation}
where $\delta_{\min}(\boldsymbol{g})=\min_j\delta_j$ and $\delta_0$ is its value at $\boldsymbol{g}^{0}$.
The overall stability objective is formulated as
\begin{equation}
\mathcal{E}_{\mathrm{stab}}(\boldsymbol{g})=
\mathcal{E}_{\mathrm{wrench}}(\boldsymbol{g})
+\lambda_F\mathcal{E}_{\mathrm{pres}}(\boldsymbol{g})
+\mathcal{E}_{\mathrm{valid}}(\boldsymbol{g}),
\label{eq:stab}
\end{equation}
where $\mathcal{E}_{\mathrm{valid}}$ omits $\mathcal{E}_{\mathrm{hold}}$ to release the supporting fingers from the human holding contacts, retains the other terms in Eq.~\eqref{eq:energy} with an increased penetration weight, and adds joint regularization and a penalty on maximum penetration beyond its initial value or 1~mm, whichever is larger. The retained $\mathcal{E}_{\mathrm{func}}$ attracts the fingertip region to $F$, whereas $\mathcal{E}_{\mathrm{pres}}$ acts only if $\delta_{\min}(\boldsymbol{g})$ exceeds $\max(\kappa,\delta_0)$.
Finally, a contact closing step moves the functional finger along the pressing direction $\boldsymbol{d}$ until its fingertip region touches $F$ and closes the supporting fingers until they touch the object.

\section{Experiments}
\label{sec:experiments}

\begin{figure*}[!t]
\centering
\includegraphics[trim=3bp 6.5bp 12bp 4bp, clip, width=0.9\textwidth]{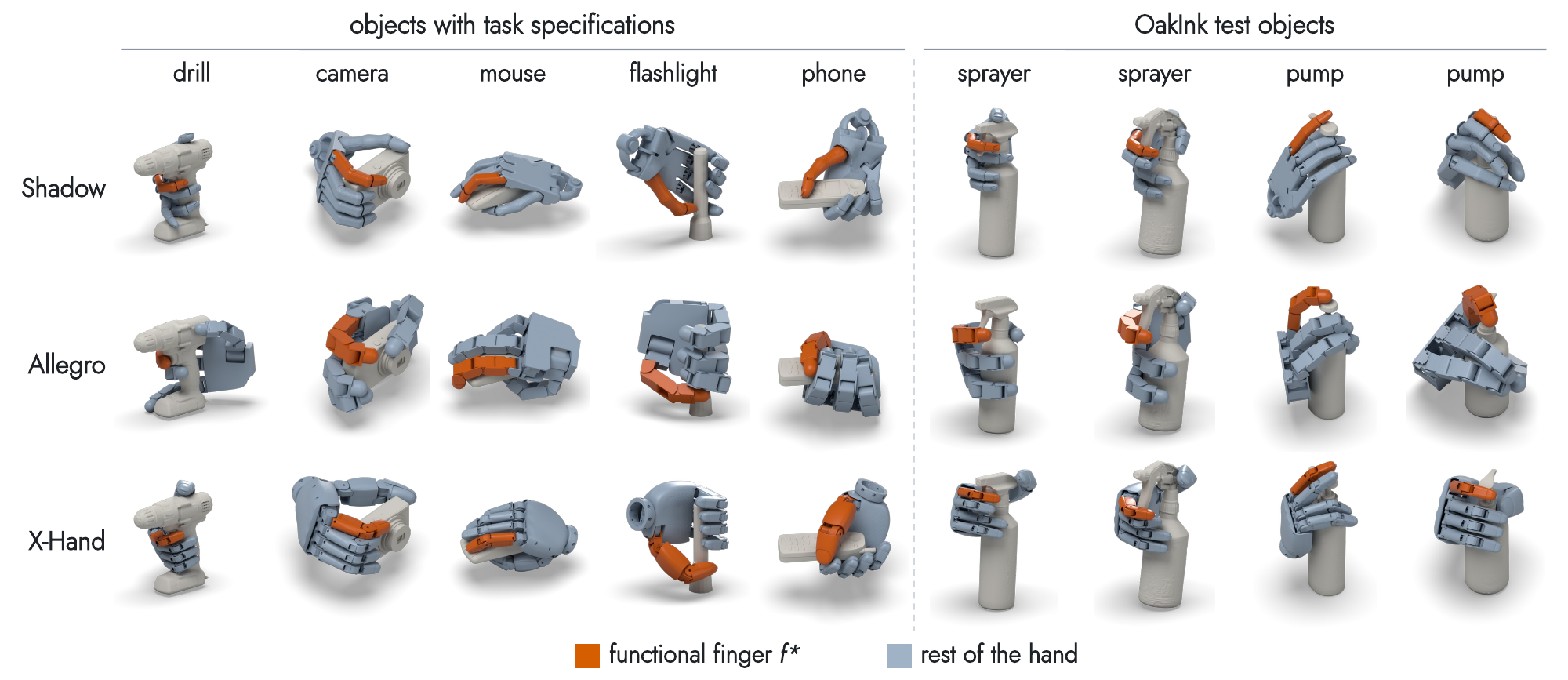}
\caption{Functional grasps synthesized by CrossFunGrasp on the nine test objects across the Shadow, Allegro and X-Hand hands.
Left: objects with annotated task specifications.
Right: OakInk test objects.
The functional finger is shown in orange, and each column uses one camera for the three hands.}
\label{fig:gallery}
\vspace{6pt}
\captionof{table}{Quantitative results of CrossFunGrasp compared with cross-embodiment and functional grasp synthesis baselines on nine objects across three dexterous hands}
\label{tab:main}
\setlength{\tabcolsep}{3pt}
\begin{tabular}{l|cccc|cccc|ccc}
\toprule
\multirow{2}{*}{Method} & \multicolumn{4}{c|}{FSR (\%) $\uparrow$} &
\multicolumn{4}{c|}{SR (\%) $\uparrow$} & FCD $\downarrow$ & SD $\downarrow$ & Div. $\uparrow$ \\
\cmidrule(lr){2-5} \cmidrule(lr){6-9}
 & Shadow & Allegro & X-Hand & \textbf{Avg.} & Shadow & Allegro & X-Hand &
 \textbf{Avg.} & (mm) & (mm) & (rad) \\
\midrule
$\mathcal{D}(\mathcal{R},\mathcal{O})$ Grasp$^\S$~\cite{wei2025dro} & 1.8 & 4.9 & 2.7 & 3.1 & 50.1 & 77.2 & 55.1 & 60.8 & 59.5 & 0.45 & \snd{0.322} \\
CEDex~\cite{wu2025cedex} & 3.9 & 5.3 & 2.6 & 3.9 & 62.9 & \snd{92.2} & \snd{80.5} & \snd{78.5} & 68.3 & \fst{0.31} & 0.291 \\
DexFuncGrasp$^\dagger$~\cite{hang2024dexfuncgrasp} & \sndR{33.4} & 17.2 & \snd{38.0} & \snd{29.6} & \sndR{67.9} & 44.6 & 75.7 & 62.7 & \sndR{10.8} & 0.70 & 0.168 \\
DexGYS$^\dagger$~\cite{wei2024dexgys} & 9.2 & 4.2 & 18.8 & 10.7 & 53.1 & 38.8 & 70.8 & 54.2 & 24.9 & 0.93 & 0.123 \\
DexTOG$^{\dagger\ddagger}$~\cite{zhang2025dextog} & 14.9 & \snd{17.3} & 14.2 & 15.5 & 56.8 & 53.6 & 61.7 & 57.4 & 19.6 & 0.55 & 0.198 \\
\textbf{CrossFunGrasp (Ours)} & \fstR{73.2} & \fst{87.9} & \fst{78.9} & \fst{80.0} & \fstR{77.5} & \fst{93.7} & \fst{85.2} & \fst{85.5} & \fstR{2.9} & \snd{0.41} & \fst{0.340} \\
\bottomrule
\end{tabular}\\[2pt]
\begin{minipage}{0.86\textwidth}\footnotesize
Dark and light green mark the best and second-best results.
Avg. and the columns FCD, SD and Div. are averages over the three hands.
$^\dagger$Generates Shadow Hand grasps only, retargeted to the other two hands (Sec.~\ref{sec:setup}).
$^\ddagger$Its training data contain the two trigger sprayers.
$^\S$Its X-Hand grasps are retargeted from its Shadow Hand grasps.
\end{minipage}
\end{figure*}

\subsection{Experimental Setup}
\label{sec:setup}

\textbf{Test objects and task specifications.}
Our test set contains nine objects of seven categories, five of which have annotated task specifications, including a power drill from the YCB set~\cite{calli2015ycb} and a camera, a mouse, a flashlight and a phone from ContactDB~\cite{brahmbhatt2019contactdb}.
The functional finger $f^*$ is the index finger for the trigger, the shutter and the left button, and the thumb for the switch of the flashlight and the call button of the phone.
The other four objects are two trigger sprayers and two lotion pumps from the OakInk test split~\cite{yang2022oakink}, for which $F$, $\boldsymbol{d}$ and $N$ are derived from the part annotation and $f^*$ is the index finger.
In the comparison with the baselines, all nine objects use the contact maps of the released ContactGen model~\cite{liu2023contactgen} and the annotated $f^*$, which isolates the grasp synthesis, and the functional human contact generation is evaluated separately in Sec.~\ref{sec:exp_generated}.

\textbf{Evaluation metrics.}
We evaluate the Shadow Hand, the four-fingered Allegro Hand and the X-Hand in Isaac Gym~\cite{makoviychuk2021isaac} and follow the evaluation protocol of~\cite{li2023gendexgrasp, wei2025dro}, in which a grasp controller closes the hand and external forces are applied to the object.
To evaluate functional grasps, the object is decomposed into convex parts with V-HACD~\cite{mamou2016vhacd}, which preserves concave regions such as trigger guards, and the functional finger keeps its synthesized joint angles.
For each method, 256 grasps are evaluated per object and hand, i.e., 6,912 grasps in total. Each grasp is evaluated three times in random batches, and the rates are averaged over the three evaluations, whereas each ablation variant is evaluated once. A difference is regarded as significant if its 95\% bootstrap confidence interval excludes zero.
\begin{itemize}
\item \textit{Success Rate (SR):} We sequentially apply forces of 0.5~m/s$^2$ times the object mass along six orthogonal directions for 1~s each.
A grasp succeeds if the object's displacement is below 2~cm after all forces are applied.
\item \textit{Functional Success Rate (FSR):} Following~\cite{agarwal2023dexfunctional, secondgrasp2026}, a successful grasp is a functional success if the fingertip region of the functional finger lies within 1~cm of the functional part at the end of closing.
\item \textit{Functional Contact Distance (FCD):} The distance from the fingertip region of the functional finger to the functional part at the end of closing~\cite{lin2026fungraspzero}, given as the median over the successful grasps.
\item \textit{Simulation Displacement (SD):} The displacement of the object at the end of the force test, averaged over the successful grasps~\cite{wu2026affordgrasp, opendexgrasp2026}.
\item \textit{Diversity (Div.):} The standard deviation of each joint angle of the hand over the successful grasps on all test objects, averaged over the joints~\cite{li2023gendexgrasp, wei2025dro}.
\end{itemize}

\textbf{Baselines.}
We compare CrossFunGrasp with two cross-embodiment grasp synthesis methods, $\mathcal{D}(\mathcal{R},\mathcal{O})$ Grasp~\cite{wei2025dro} and CEDex~\cite{wu2025cedex}, and three functional grasping methods, DexFuncGrasp~\cite{hang2024dexfuncgrasp}, DexGYS~\cite{wei2024dexgys} and DexTOG~\cite{zhang2025dextog}.
CEDex uses the same contact maps as our method, and DexGYS and DexTOG take language instructions in the format of their training data that describe our tasks.
The three functional grasping methods generate Shadow Hand grasps only, which are retargeted to the other two hands with AnyTeleop~\cite{qin2023anyteleop}, and DexFuncGrasp and DexGYS are retrained without our test objects.

\textbf{Implementation.}
The CVAE of the functional human contact generation is trained on 36,885 human grasps from AffordPose~\cite{jian2023affordpose} and OakInk~\cite{yang2022oakink}, which cover 1,619 objects of 28 categories, and $K=64$ samples are drawn per object at inference.
For each contact map, we optimize 64 grasp configurations and retain the 16 with the lowest energy.
For each object and hand, we synthesize 256 grasps from 16 contact maps at an average of 2.69~s per grasp on an NVIDIA RTX 5070 Ti GPU.

\subsection{Comparison with Baselines}
\label{sec:exp_baselines}

\begin{figure*}[!t]
\centering
\includegraphics[trim=0 2.5bp 0 1.5bp, clip, width=0.9\textwidth]{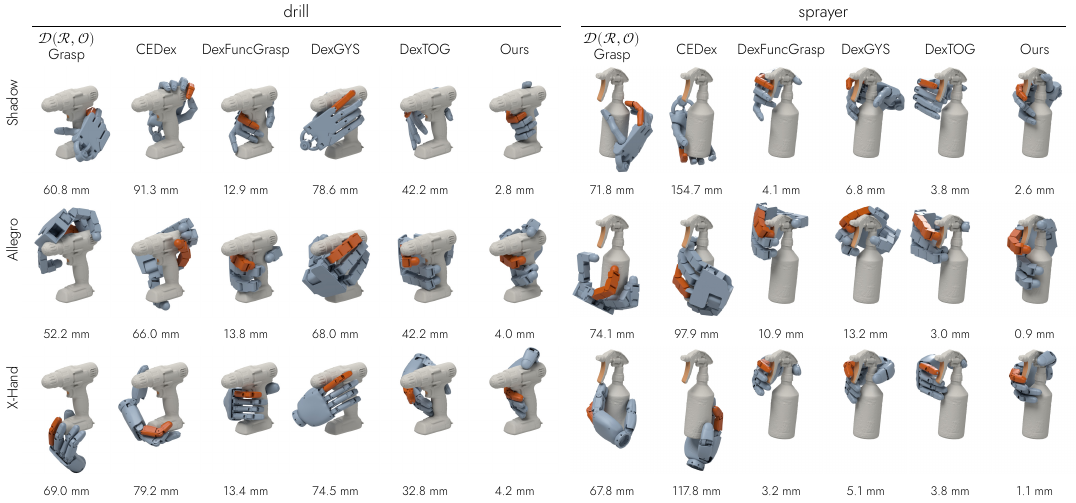}
\caption{Qualitative comparison on the power drill and a trigger sprayer across the three hands.
For each method and hand, a successful grasp close to the median FCD is shown, with its FCD below.
The functional finger is shown in orange and the functional part in light orange.}
\label{fig:qualitative}
\end{figure*}

\begin{figure}[!t]
\centering
\includegraphics[trim=0 3bp 0 3bp, clip, width=0.9\columnwidth]{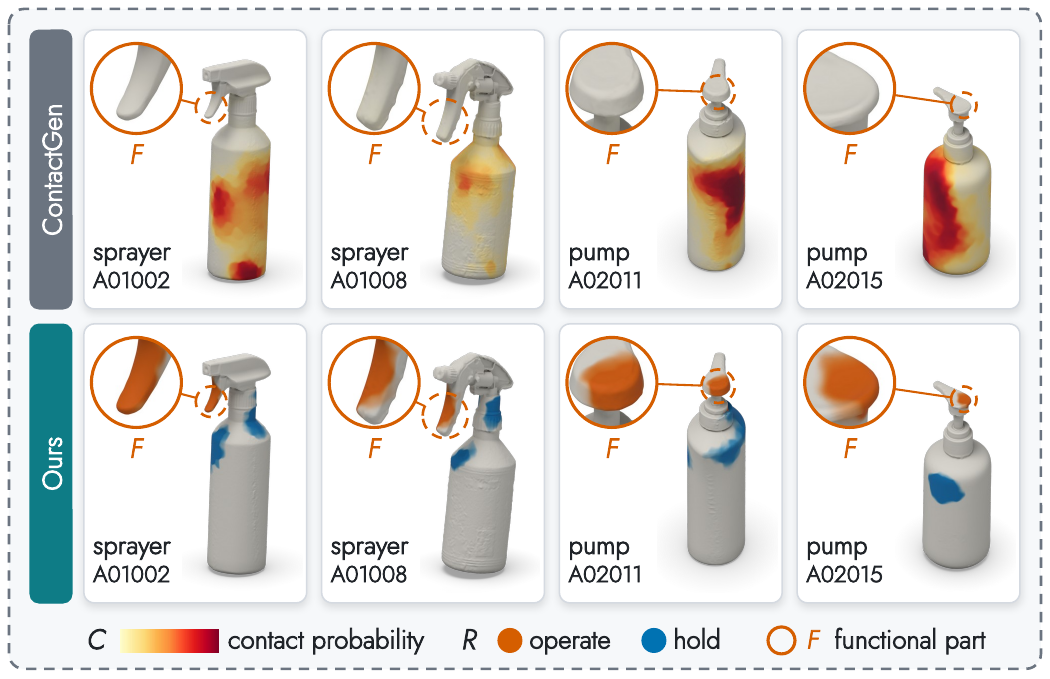}
\caption{Contact maps on the four OakInk test objects.
Top: the original ContactGen, whose contacts concentrate on the body.
Bottom: our functional human contact maps, with operating contacts (orange) on the trigger or pump head and holding contacts (blue) on the neck and body.
Circles enlarge $F$.}
\label{fig:contact_maps}
\end{figure}

Table~\ref{tab:main} reports the quantitative results, and Figs.~\ref{fig:gallery} and~\ref{fig:qualitative} show the qualitative results.
The cross-embodiment methods hold the object but do not operate it, and in Fig.~\ref{fig:qualitative} their functional finger stays at least 5~cm from the functional part.
CEDex and $\mathcal{D}(\mathcal{R},\mathcal{O})$ Grasp hold the object in 78.5\% and 60.8\% of their grasps on average, whereas only 3.9\% and 3.1\% are functional successes.
With the same contact maps as CEDex, CrossFunGrasp reaches an FSR of 73.2\%, 87.9\% and 78.9\% on the three hands.
Its SR exceeds that of CEDex on every hand, and the gain is significant on the Shadow Hand and the X-Hand.
Compared with a method that aims at stable grasps only, it therefore adds function without losing stability.

The functional grasping methods depend on their training categories and on the target hand.
On the Shadow Hand, DexFuncGrasp has an SR close to ours on the five objects in its training categories (71.1\% versus 76.1\%) but an FSR of 46.5\% against our 71.2\%, and on the four other objects its FSR falls to 17.2\%, against our 75.8\%.
On the same hand, DexGYS, whose training data cover the categories of the OakInk objects and the camera, reaches an FSR of 20.0\% on the OakInk objects and 0.7\% on the other five objects.
Averaged over the three hands, DexTOG reaches 29.6\% on the four objects of its task categories, against our 84.0\%, and 4.2\% on the others.
Within its training categories, the FSR of DexFuncGrasp drops from 46.5\% on the Shadow Hand to 24.7\% after retargeting to the Allegro Hand.
CrossFunGrasp is not trained on any robot hand and reaches an FSR of at least 73.2\% on every hand.

To rule out that a baseline operates the functional part with another finger, we also count a hit by any finger as functional.
CrossFunGrasp still exceeds every baseline on every hand by at least 26.8 points, and all differences are significant.
The low FSR of the baselines is therefore not caused by the choice of the functional finger.
CrossFunGrasp has the lowest FCD on every hand (2.9~mm on average against at least 10.8~mm for the baselines), the highest diversity and the second-lowest SD.

\subsection{Evaluation of Functional Human Contact Generation}
\label{sec:exp_generated}

\begin{table}[!t]
\caption{Ablation Study on the Functional Alignment Objective $\mathcal{E}_{\mathrm{func}}$}
\label{tab:abl_role}
\centering
\setlength{\tabcolsep}{3.6pt}
\begin{tabular}{l|ccc|ccc}
\toprule
\multirow{2}{*}{Method} & \multicolumn{3}{c|}{FSR (\%) $\uparrow$} &
\multicolumn{3}{c}{SR (\%) $\uparrow$} \\
\cmidrule(lr){2-4} \cmidrule(lr){5-7}
 & Shadow & Allegro & X-Hand & Shadow & Allegro & X-Hand \\
\midrule
w/o $\mathcal{E}_{\mathrm{func}}$ & 43.7 & 45.6 & 28.0 & \textbf{82.5} & 94.0 & 85.3 \\
w/ $\mathcal{E}_{\mathrm{func}}$ & \textbf{72.3} & \textbf{88.2} & \textbf{79.5} & 76.3 & \textbf{94.2} & \textbf{85.7} \\
\bottomrule
\end{tabular}\\[2pt]
\begin{minipage}{0.9\columnwidth}\footnotesize
Eight contact maps per object, the same for both rows.
\end{minipage}
\end{table}

\begin{table}[!t]
\caption{Ablation Study on the Refinement Steps}
\label{tab:abl_refine}
\centering
\setlength{\tabcolsep}{2.4pt}
\begin{tabular}{ccc|ccc|ccc}
\toprule
\multirow{2}{*}{Place} & \multirow{2}{*}{Close} & \multirow{2}{*}{Stab} & \multicolumn{3}{c|}{FSR (\%) $\uparrow$} &
\multicolumn{3}{c}{SR (\%) $\uparrow$} \\
\cmidrule(lr){4-6} \cmidrule(lr){7-9}
 & & & Shadow & Allegro & X-Hand & Shadow & Allegro & X-Hand \\
\midrule
-- & -- & -- & 63.6 & 83.4 & 67.7 & 68.6 & 88.4 & 74.9 \\
\checkmark & -- & -- & 63.9 & 84.2$^*$ & 68.6$^*$ & 69.0 & 88.8 & 74.7 \\
\checkmark & \checkmark & -- & 69.2$^*$ & 85.5$^*$ & 74.0$^*$ & 73.7$^*$ & 89.5 & 80.0$^*$ \\
\checkmark & \checkmark & \checkmark & \textbf{73.2}$^*$ & \textbf{87.9}$^*$ & \textbf{78.9}$^*$ & \textbf{77.5}$^*$ & \textbf{93.7}$^*$ & \textbf{85.2}$^*$ \\
\bottomrule
\end{tabular}\\[2pt]
\begin{minipage}{0.9\columnwidth}\footnotesize
Place: functional finger placement.
Close: contact closing.
Stab: stability optimization.
$^*$Significant gain over the previous row.
\end{minipage}
\end{table}

\begin{figure*}[!t]
\centering
\includegraphics[trim=0 3.5bp 0 3.5bp, clip, width=0.9\textwidth]{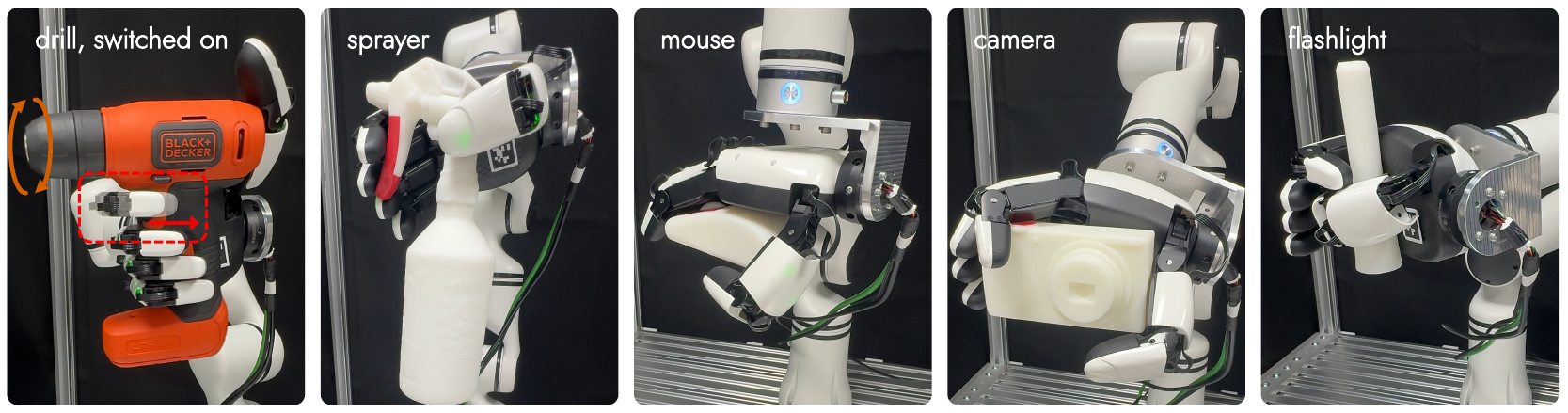}
\caption{Functional grasps executed by the X-Hand on the five real objects after the lift.
The drill panel overlays the photos taken before and after the functional finger presses the trigger (red box), and the orange arrows mark the spinning chuck.}
\label{fig:real_grasps}
\end{figure*}

To assess whether the finger roles can be inferred from human grasps, we evaluate the functional human contact generation on the four OakInk~\cite{yang2022oakink} objects, whose categories have training grasps with operating contacts (Fig.~\ref{fig:contact_maps}).
Of the 256 samples of our model, 150 contain operating contacts, 128 pass the task filter and 118 of them select the index finger, which is $f^*$ of the task specification.
ContactGen~\cite{liu2023contactgen} has no role map, and when its contacts on $F$ are taken as operating contacts, the filter accepts only one of its 256 samples.
With the generated maps and the inferred $f^*$, CrossFunGrasp reaches an FSR of 81.5\%, 95.4\% and 79.4\%, compared with 78.4\%, 95.2\% and 78.3\% with the ContactGen maps and the annotated $f^*$, and the differences are not significant.
The finger roles can therefore be inferred from human grasps on these categories and replace the annotation of $f^*$ without lowering the FSR.

\subsection{Ablation Study}
\label{sec:exp_ablation}

\textbf{Functional alignment.}
Removing $\mathcal{E}_{\mathrm{func}}$ lowers the FSR by at least 28.6 points on every hand (Table~\ref{tab:abl_role}), which is the largest effect of any component.
On the Shadow Hand, the SR is 6.2 points higher without $\mathcal{E}_{\mathrm{func}}$, which shows that placing the functional finger restricts the supporting fingers.
On the other two hands, the SR differs by at most 0.4 points.
Without $\mathcal{E}_{\mathrm{func}}$, the functional finger reaches $F$ before the placement in 15.5\% to 24.1\% of the grasps, compared with 93.0\% to 96.5\% for the full method, and the placement raises this share only to 31.5\% to 54.0\%.
The functional finger therefore has to be aligned together with the supporting fingers, since the placement afterwards recovers the function only in part.

\begin{table}[!t]
\caption{Functional Success Rate and Success Rate of CrossFunGrasp with the
X-Hand on Five Real Objects}
\label{tab:real}
\centering
\setlength{\tabcolsep}{5pt}
\begin{tabular}{l|ccccc|c}
\toprule
 & Drill & Sprayer & Mouse & Camera & Flashlight & Total \\
\midrule
FSR $\uparrow$ & 7/10 & 10/10 & 6/10 & 9/10 & 7/10 & 39/50 \\
SR $\uparrow$ & 8/10 & 10/10 & 7/10 & 10/10 & 9/10 & 44/50 \\
\bottomrule
\end{tabular}
\end{table}

\textbf{Grasp validity.}
On the X-Hand, $\mathcal{E}_N$ lowers the share of grasps touching $N$ from 40.5\% to 6.8\%, and $\mathcal{E}_{\mathrm{pen}}$ lowers the median penetration from 13.2~mm to 0.9~mm and raises the share of grasps within 2~mm of penetration from 0.0\% to 92.7\%.
Both terms are therefore required for valid grasps.

\textbf{Refinement.}
In Table~\ref{tab:abl_refine}, identical grasps across rows are evaluated once.
The placement raises the FSR by 0.3 to 0.9 points, as few grasps require it, and the contact closing by 1.3 to 5.4 points.
The stability optimization raises the FSR by 2.4 to 4.9 points and the SR by 3.8 to 5.2 points, and both gains are significant on every hand.
Without it, the share of grasps within 2~mm of penetration drops by 14.6 to 21.0 points.
Stability can therefore be improved under the functional constraint without losing the function.

\subsection{Real-Robot Experiments}
\label{sec:exp_real}

We deploy the grasps on a RealMan RM75-B arm with a right X-Hand.
The object is segmented with SAM~\cite{kirillov2023segment} in the RGB-D image of an Intel RealSense D435 camera and its point cloud is completed with PCN~\cite{yuan2018pcn}, as in~\cite{wu2026diffmorphgrasp}.
The grasp is synthesized on the completed point cloud, to which $\mathcal{S}$ is transferred by registering the annotated object model, and is then transformed into the robot frame.
The arm moves the hand through a pre-grasp pose to the grasp pose, the supporting fingers close, and the arm lifts the object by 15~cm and holds it for 5~s.
A trial succeeds if the object stays in the hand, and it is a functional success if the functional finger also rests on the functional part, which is confirmed with the fingertip tactile sensors of the X-Hand and by visual inspection.
We test the YCB power drill and 3D-printed replicas of one trigger sprayer, the mouse, the camera and the flashlight, which are printed at full scale and weighted to their masses in simulation.
As shown in Table~\ref{tab:real} and Fig.~\ref{fig:real_grasps}, CrossFunGrasp achieves an FSR of 78.0\% and an SR of 88.0\% over the 50 trials.
In six trials, the object slips because of its smooth surface, and in five others, it is held but the functional finger is off the functional part.
After the lift, only the functional finger moves 5~mm along $\boldsymbol{d}$ to press the trigger, which switches the drill on in six of its seven functional successes.
The synthesized grasps can therefore be executed on a real hand and used to operate the drill.

\section{Conclusion and Discussion}
\label{sec:conclusion}

This paper presented CrossFunGrasp, a cross-embodiment functional grasp synthesis framework that separates the operating contacts of a human grasp from its holding contacts, aligns both with the kinematic structure of each hand and optimizes grasp stability under functional constraints.
On three hands and nine test objects, it reaches an average FSR of 80.0\% and an SR of 85.5\%, against at most 29.6\% and 78.5\% for the baselines, and its FSR on a real X-Hand is 78.0\%.
The results show that stability alone does not ensure function, as the most stable baseline has an FSR of 3.9\%.
The functional finger has to be aligned together with the supporting fingers, after which stability can be improved without losing the function.

The main limitation of CrossFunGrasp is that objects whose categories lack part annotations or human grasps that operate them require a task specification annotated once per object.
Future work will infer the task specification from a language instruction with a vision-language model~\cite{opendexgrasp2026}, which would remove this per-object annotation.
Another limitation is that each grasp has a single functional finger, which excludes tasks with several operating fingers, such as cutting with scissors.
Assigning a role map and an alignment objective to each operating finger would extend the synthesis to such tasks.

\bibliographystyle{IEEEtran}
\bibliography{references}

\end{document}